\documentclass{article}

\usepackage{microtype}
\usepackage{graphicx}
\usepackage{booktabs}
\usepackage{colortbl}
\definecolor{ourrow}{gray}{0.93}
\usepackage[hyperfootnotes=false]{hyperref}
\usepackage[preprint]{icml2027}

\ifdefined\ispreprint
  \makeatletter
  \renewcommand{\printAffiliationsAndNotice}[1]{%
    \global\icml@noticeprintedtrue
    {\let\thefootnote\relax\footnotetext{\hspace*{-\footnotesep}\Notice@String}}%
  }
  \makeatother
\fi

\usepackage{amsmath}
\usepackage{amssymb}
\DeclareMathOperator{\softmax}{softmax}

\newcommand{\Model}{\mbox{the decision model}}
\ificmlshowauthors
  \renewcommand{\Model}{\mbox{jina-decision-v1}}
  \icmltitlerunning{jina-decision-v1: A Token the Model Never Generates}
\else
  \icmltitlerunning{Causal Decision Models with Marker Heads}
\fi

\begin{document}

\twocolumn[
  \ificmlshowauthors
    \icmltitle{\texorpdfstring{\texttt{jina-decision-v1}: Efficient Decisions\\ from a Token the Language Model Never Generates}{jina-decision-v1: Efficient Decisions from a Token the Language Model Never Generates}}
  \else
    \icmltitle{Causal Decision Models with Marker Heads for Caller-Defined Answer Sets}
  \fi
  \ifdefined\ispreprint
    \begin{center}
      \textbf{Antonis Krasakis} \quad \textbf{Emilia Garcia Casademont} \\
      \textbf{Feng Wang} \quad \textbf{Han Xiao}\par\vspace{0.55em}
      Jina AI \textit{by} Elastic \\
      33 New Montgomery Street, San Francisco, CA 94105, USA \\
      \href{mailto:research@jina.ai}{\texttt{research@jina.ai}}
    \end{center}
    \hypersetup{pdfauthor={Antonis Krasakis, Emilia Garcia Casademont, Feng Wang, Han Xiao}}
  \else
    \begin{icmlauthorlist}
      \icmlauthor{Antonis Krasakis}{jina}
      \icmlauthor{Emilia Garcia Casademont}{jina}
      \icmlauthor{Feng Wang}{jina}
      \icmlauthor{Han Xiao}{jina}
    \end{icmlauthorlist}
    \icmlaffiliation{jina}{Jina AI by Elastic, San Francisco, CA, USA}
    \icmlcorrespondingauthor{Jina AI Research}{research@jina.ai}
  \fi
  \icmlkeywords{decision models, classification, weight averaging, mixture of experts}
  \vskip 0.3in
]

\printAffiliationsAndNotice{}

\begin{abstract}
Software often needs a closed decision inside its control flow, such as which team receives a ticket or whether an agent may run a tool call.
We present \Model{}, which takes a text state and one or more closed questions and returns a distribution over the answers each question offers.
It adapts Gemma~4 26B-A4B, a mixture-of-experts model with 25.2B parameters and 3.8B active per token. Answer markers come from a separate embedding table, and a 267-row head scores them from the final prompt state, so no answer is generated.
We train three low-rank fine-tunes with nested parameter targets on one mixture of general and security decisions and average them.
We also assemble a security benchmark of 14 tasks over agent guardrails, policy and refusal, and security reasoning and triage, from 30 open-licence source repositories.
\Model{} scores 82.3 on this benchmark, 7.9 points above the best external system, and 69.81 on the public text Decision Index 0.3, the highest among the systems we compare.
\ificmlshowauthors
The weights are released at \url{https://huggingface.co/jinaai/jina-decision-v1} under CC BY-NC 4.0.
\fi
\end{abstract}

\section{Introduction}
\label{sec:intro}

Many programs need a closed decision inside their control flow: a support desk routes a ticket to one of the teams it lists, an agent checks whether a tool call is safe to run, and a triage system places a report on a severity scale. The program supplies the candidate answers and their meaning with each request, and acts on the probability of each answer to route, block, defer, or request review. Decision models serve this interface \citep{liu2026decision,perplexity2026decider,chen2026clef,microsoft2026decision}: given a state and one or more closed questions, they return a distribution over the offered answers.

Security decisions are where this interface carries the most risk. Agent guardrails, prompt-injection detection, and secret-exfiltration checks run on untrusted text at every step of an agent, and one missed decision lets a harmful action through. The public Decision Index groups its benchmarks into knowledge, language, retrieval, tools, and arts, with no security area \citep{decisionindex}, so we assemble a security benchmark from open-licence sources with official evaluation splits and train for both.

We present \Model{}, built on a causal mixture-of-experts decoder. It tags each candidate answer with a token from a separate marker inventory, and a small head scores the markers from the final prompt position, so no answer string is generated. Each question is scored in its own sequence, and questions about the same state reuse its key-value cache.

We make three contributions. First, a marker parameterization for a pretrained causal decoder: offered answers are tokens from a separate table, and a small head scores them from the final prompt state. Second, a security benchmark of 14 tasks over agent guardrails, policy and refusal, and security reasoning and triage. Third, a training recipe that averages three nested low-rank updates fitted on one mixture of general and security decisions; it keeps both skills in one model, where specialists trained one after another give up one for the other.

Section~\ref{sec:model} describes the model, Section~\ref{sec:training} the objective and the training recipe, and Section~\ref{sec:eval} the benchmarks and the results.

\section{Decision Model}
\label{sec:model}

\paragraph{Task.}
A request contains a state (text or a JSON value rendered as text) and one or more closed questions with caller-supplied criteria. A \emph{choice} question offers 1--255 named options and returns the most probable option and the option distribution. A \emph{binary} question (called \texttt{noul} in the API) returns the probability of yes; either side may have a description. An \emph{ordinal} question (called \texttt{score}) offers 2--10 ordered levels and returns their distribution and expected zero-based level index. Probabilities are conditional on the offered answer set and are not normalized across questions.

\begin{figure}[t]
  \centering
  \includegraphics[width=\linewidth]{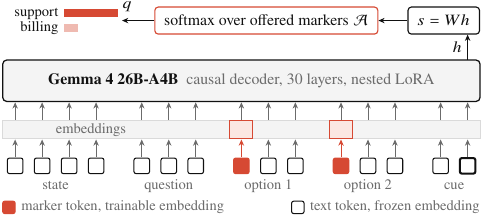}
  \caption{Scoring a two-option choice question. Each option is tagged with a marker token whose embedding comes from a separate trainable table; text tokens keep their frozen embeddings. The marker head reads the final prompt state \(h\) at the cue, and serving normalizes only over the offered markers \(\mathcal{A}=\{m_0,m_1\}\). No answer token is generated.}
  \label{fig:forward}
\end{figure}

\paragraph{Architecture.}
The backbone is the instruction-tuned Gemma~4 26B-A4B \citep{gemmateam2026gemma4}, with 25.2B parameters, 3.8B active per token, 30 layers, and hidden size 2816. It retains causal attention and the expert routing of the backbone. The original token embeddings remain frozen. A separate input table contains 267 trainable marker rows: 255 for choice options, 10 for ordinal levels, and two for yes and no. The marker IDs follow the pretrained vocabulary, and the marker table uses the embedding scale of the backbone. A separate bias-free head \(W\in\mathbb{R}^{267\times2816}\) maps the final prompt state \(h\) to one logit per marker. The marker embedding and head add about 1.50M parameters.

\paragraph{Prompt and readout.}
The user turn contains the state, one question, the tagged options, and the cue ``The marker:'' (Figure~\ref{fig:forward}; Appendix~\ref{app:prompt}). We apply the chat template of the backbone with thinking disabled and read \(h\) at the final prompt token. Choice and ordinal marker IDs identify prompt slots and carry no fixed meaning. Questions about the same state do not attend to each other. We leave the causal attention of the backbone unchanged, so the identical token prefix is an ordinary key-value cache: a later question reuses the cached state and prefills only the tokens that follow it.

\paragraph{Inference.}
One forward pass over the prompt produces the marker logits \(s=Wh\) and does not sample a continuation. Let \(\mathcal{M}\) be the marker inventory and \(\mathcal{A}\subseteq\mathcal{M}\) the markers this question offers. At temperature \(T>0\), the returned distribution is over those markers only,
\begin{equation}
  \label{eq:presented}
  q_i(T)=\frac{\exp(s_i/T)}{\sum_{j\in\mathcal{A}}\exp(s_j/T)},
  \qquad i\in\mathcal{A}.
\end{equation}
The answer is this distribution, and no token is generated.

\section{Training}
\label{sec:training}

\subsection{Objective}
\label{sec:objective}

Each row supplies a target distribution \(r\), either a one-hot label or a soft target, with zero mass on unoffered markers. For training, \(T=1\) and \(p=\softmax(s)\) is normalized over all of \(\mathcal{M}\). The negative log likelihood decomposes as
\begin{equation}
  \label{eq:nll}
  -\sum_{i\in\mathcal{M}}r_i\log p_i
  =-\log p(\mathcal{A})-\sum_{i\in\mathcal{A}}r_i\log q_i(1).
\end{equation}
Here \(p(\mathcal{A})=\sum_{i\in\mathcal{A}}p_i\). The first term penalizes assigning probability mass to any unoffered marker. The second matches the target within the offered set, as used at inference.

We add an auxiliary loss on \(q=q(1)\), weighted by \(\lambda=0.85\). For choice and binary rows it is the multiclass Brier score \citep{brier1950}, \(\sum_{i\in\mathcal{A}}(q_i-r_i)^2\), which JevTuner applies to closed-set decisions \citep{jevtuner}. For ordinal rows it is the expected squared distance between a level drawn from \(q\) and a level drawn from \(r\),
\begin{equation}
  \label{eq:ordinal}
  \sum_{i,j\in\mathcal{A}}q_i r_j(z_i-z_j)^2,
  \qquad z_i=\frac{k_i}{|\mathcal{A}|-1},
\end{equation}
where \(k_i\) is the zero-based level index. When \(r\) places all of its mass on one level, this is the tokenized Brier score of ConfTuner \citep{li2025conftuner}. The distance favors nearby levels. The likelihood remains active for every question type. Training uses no token-level language-modeling loss or ranking-based post-training.

\subsection{Nested LoRA updates}
\label{sec:arms}

Adapting a sparse mixture-of-experts (MoE) backbone with LoRA \citep{hu2022lora} poses a capacity trade-off: adapting attention projections alone exposes 13.0M trainable parameters on Gemma~4 26B-A4B, whereas adapting the routed experts exposes 496M. Each adaptation stage therefore trains three arms from a shared initialization \(\theta_0\) on the same data and loss, using nested LoRA target sets:
\begin{itemize}
  \item \emph{Attention} (13.0M LoRA parameters): query, key, value, and output projections.
  \item \emph{MLP} (20.1M): attention projections plus the dense MLP gate, up, and down projections.
  \item \emph{Experts} (496M): attention and dense MLP projections plus the gate-up and down projections of the routed experts.
\end{itemize}
All three arms train the 1.50M marker parameters in full and use rank \(r=16\), \(\alpha=32\), and a LoRA+ learning-rate ratio of 16 \citep{hayou2024loraplus}.

Let \(\Delta_A,\Delta_M,\Delta_E\) denote the weight deltas (\emph{task vectors}; \citealp{ilharco2023editing}) obtained after folding the adapter of each arm into \(\theta_0\). We average the three checkpoints in float32 and store the result in bfloat16:
\begin{equation}
  \label{eq:merge}
  \bar\theta=\theta_0+\tfrac{1}{3}(\Delta_A+\Delta_M+\Delta_E).
\end{equation}
Because the adapted subsets are nested, Equation~\ref{eq:merge} combines model-soup averaging \citep{wortsman2022soups} with group-scaled task arithmetic \citep{ilharco2023editing}: marker and attention parameters take the unweighted mean of three runs, dense MLP parameters keep \(\tfrac{2}{3}\) of the mean of two runs, and routed expert parameters keep \(\tfrac{1}{3}\) of a single run. Because routing layers remain frozen and only the Experts arm adapts routed expert weights, averaging preserves a shared routing basis and never combines conflicting expert updates. This implicit shrinkage damps drift in the 496M-parameter expert matrices while reducing run-to-run variance on the shared projections. Section~\ref{sec:eval} compares the individual arms against their merge.

\subsection{Stages and data}
\label{sec:merge}

\paragraph{Marker alignment.}
The backbone stays frozen.
We initialize each input marker from the mean pretrained embedding, and the marker head from the mean pretrained output row plus Gaussian noise scaled by the per-coordinate standard deviation.
One run trains only these new parameters.
The three nested arms start from this checkpoint.

\paragraph{General adaptation.}
Three nested arms start from the aligned checkpoint and train on the same general mixture, which covers language, reasoning, retrieval, tool use, safety, and calibration, among other tasks. Their equal-weight average is the general merge.

\paragraph{Domain adaptation.}
Training one specialty after another moves the shared weights toward the latest mixture and gives up skill on the earlier ones.
Section~\ref{sec:eval} compares a chain of such specialties with the joint stage.
The joint stage keeps one mixture for every arm: general decision data, filled in with additional security decisions, together with rehearsal of the earlier skills.
The joint stage starts from the general-plus-arts checkpoint, a 3:1 average of a continued general merge and a separate arts adaptation (Appendix~\ref{app:recipe}), whereas the sequential chain branches from an earlier attention-only arts merge.
Appendix~\ref{app:recipe} records the mixture shares and that adaptation.

\paragraph{Failure-mode data.}
Public scores and a manual review identified three recurring errors: confusion between similar labels, action without adequate evidence, and misleading evidence.
A category was kept only when that review found a real model error and pplx-decider-v1.3 led our earlier model by more than five points on the corresponding public benchmark \citep{perplexity2026decider}.
The added rows are new examples of the selected error, and no evaluation item is copied into training.
They come from a source training split, from the same program that builds the evaluation items, run on new inputs, or from model-generated candidates that must parse and be unique.
For example, home-appliance states use that program with new household and device identifiers.
Before a row enters the mixture, its state is decoded, normalized, and hashed, and any state that matches an evaluation item is removed.
The written subsets are checked again the same way (Appendix~\ref{app:gaps}).

\paragraph{Marker augmentation.}
On 60\% of training rows, choice options may be permuted (keeping the last option fixed) and tagged with a sampled set of markers in inventory order. Ordinal rows can use evenly spaced marker IDs without changing level order; binary rows can swap the yes and no blocks without changing their meaning. The remaining rows use the inference layout. Fixing the last choice preserves references such as ``none of the above.''

\section{Evaluation}
\label{sec:eval}

\subsection{Protocol}
\label{sec:protocol}

\paragraph{Public Decision Index 0.3.}
We use the text suite and its \emph{balanced skill} metric \citep{decisionindex}; the Full leaderboard score additionally includes private tests and is not used here. The index combines 37 headline benchmarks in five areas. Its scorer accounts for unanswered and unsupported requests, corrects for chance or normalizes against the reference loss of each benchmark, and weights the area scores on a 0--100 scale (Appendix~\ref{app:eval}). Choice uses the predicted label; binary decisions use a \(0.5\) threshold where the benchmark requires a hard label. The archived runs use matching suite manifests and each completed all 140{,}620 scored rows. Each system renders the requests with its own inference adapter.

\paragraph{Security benchmark.}
We organize the tasks and scoring into a security benchmark covering agent guardrails, policy and refusal, and security reasoning and triage.
Version 1 uses only open-licence sources with official evaluation splits: 96 dataset--question-type entries from 30 source repositories, grouped into 69 dataset families and 14 tasks, with 56{,}670 rows that may share states.
We report the reliable view of this version, evaluated with the calibrated serving temperatures.
SI in Table~\ref{tab:results} is the equal-weight mean of the 14 tasks.
Entries are averaged within dataset families, families within tasks, and tasks with equal weight.
In the side-accuracy view, which gives SI, hard-label binary entries use side accuracy at \(0.5\); other entries use a type-specific chance-corrected competence (Appendix~\ref{app:eval}).
The competence view reports competence for every entry.

\paragraph{Temperature fitting.}
For our calibrated runs, we fit one scalar temperature per question type on a separate dataset disjoint from every benchmark, and apply that same fit to every benchmark. The external runs use their own scoring implementations without this additional fit. The reported security scores use this fit; they are not a held-out estimate of probability calibration.

\begin{table}[t]
  \caption{Results of \Model{}, its training stages, and external models. DI is the public text Decision Index 0.3. SI is the 14-task score on the security benchmark we assemble. Higher is better in both columns. Bold marks the best value per column; underline marks the best external system. The shaded row is \Model{}. A dash means that model was not scored on that benchmark. }
  \label{tab:results}
  \centering
  \small
  \setlength{\tabcolsep}{4pt}
  \begin{tabular}{@{}lrr@{}}
    \toprule
    \textbf{System} & \textbf{DI} & \textbf{SI} \\
    \midrule
    \multicolumn{3}{@{}l}{\textbf{Ours (calibrated)}} \\
    General merge & 62.58 & -- \\
    General-plus-arts & 66.00 & 74.0 \\
    Sequential (best DI) & 67.52 & -- \\
    Sequential (best security) & 67.00 & 82.0 \\
    \rowcolor{ourrow}\Model{} (joint, 5k) & \textbf{69.81} & \textbf{82.3} \\
     \midrule
    \multicolumn{3}{@{}l}{\textbf{Open models}} \\
    pplx-decider-v1.3 (27B) & \underline{69.70} & \underline{74.4} \\
    Clef (27B) & 60.80 & 70.2 \\
    Strands Decider v2 (26B-A4B) & 69.00 & 72.4 \\
    \midrule
    \multicolumn{3}{@{}l}{\textbf{Proprietary models}} \\
    Jev 1.14 & 60.69 & 70.1 \\
    Microsoft-Decision-1.1 & 60.79 & 70.6 \\
    Gemini Decision 1\textsuperscript{a} & 58.54 & 72.3 \\
    GPT-6 Luna\textsuperscript{a} & 47.33 & 67.6 \\
    \bottomrule
  \end{tabular}
  \par\smallskip
  {\raggedright\footnotesize \textsuperscript{a}Security Index scored on answered rows only: Gemini declined 0.2\% of rows and GPT-6 Luna 0.4\%; declined rows are excluded from the score.\par}
\end{table}

\subsection{Results}

\paragraph{Training stages.}
Table~\ref{tab:results} lists the models along one training lineage and its two branches.
The general merge scores 62.58, with arts its weakest area at 0.46; the arts adaptation lifts the index to 66.00 and that area to 0.58.
From that shared start, the sequential chain trains one specialty after another; its best security model reaches SI 82.0 at a DI of 67.00, 0.52 below the best DI model of the chain.
The joint run trains on one mixture for 5{,}000 steps from the same start and leads both columns: 69.81 on the index and 82.3 on SI, 0.3 above the security specialist.

\paragraph{Nested LoRA ablation.}
Table~\ref{tab:arms-vs-merge} compares single LoRA arms against their 1:1:1 linear merge at \(T=1\) on a 6{,}486-row Decision Index subset and 18 public security lanes. The best single arm shifts by stage: Attention leads the long General stage (29.0 vs.\ 27.7 for Experts), whereas Experts leads the shorter domain stages. The linear merge beats every single arm across all four stages (+0.4 to +1.6) and also outperforms a 3-arm output probability ensemble on every Decision Index stage (28.7, 34.3, and 36.3).

Two General-stage controls isolate the mechanism. Replacing the linear merge with unshrunk task arithmetic over the same three checkpoints, which keeps the \(\tfrac{1}{3}\) attention mean but leaves MLP and expert deltas unscaled, drops skill by 2.6 points (30.6 to 28.0). A 2-way merge of only the two weaker arms (MLP and Experts) already reaches 30.3, showing that shrinking the 496M-parameter expert update drives most of the gain. Per-dataset scores reflect this plasticity--stability trade-off: Experts gains sharply on hard new tasks (CLadder 52.0 vs.\ 0.0 for Attention) while forgetting pretrained reasoning (GPQA 4.0 vs.\ 23.6; CRUXEval 0.0 vs.\ 19.7). Unshrunk task arithmetic inherits that forgetting (GPQA 0.4, CRUXEval 0.0), whereas the linear merge retains pretrained reasoning (GPQA 20.9, CRUXEval 17.7) with partial CLadder gains (22.7). The merge also cuts worst-case single-dataset regressions from \(-16.0\)/\(-22.7\) to \(-5.3\) in General (and \(-6.7\)/\(-10.7\) to \(-4.7\) in Sequential).

\begin{table}[t]
  \caption{Start checkpoint, single LoRA arms, and merges (1:1:1 unless noted) at \(T=1\). DI subset: mean skill over 41 datasets (6{,}486 rows); Security: mean competence over 18 public lanes (both chance-corrected). Best single arm is italicized; overall best is bold. Stratified paired bootstrap (\(p < 0.05\)): \(^\dagger\) above best single arm; \(^\ddagger\) below 1:1:1 merge.}
  \label{tab:arms-vs-merge}
  \centering
  \small
  \setlength{\tabcolsep}{3.5pt}
  \begin{tabular}{@{}llrrrrr@{}}
    \toprule
    \textbf{Stage} & \textbf{Metric} & \textbf{Start} & \textbf{Attn} & \textbf{MLP} & \textbf{Exp.} & \textbf{Merge} \\
    \midrule
    General & DI subset & 20.3 & \textit{29.0} & 28.5 & 27.7 & \textbf{30.6}\(^\dagger\) \\ 
    \multicolumn{6}{@{\quad}l}{\footnotesize 2-way merge (MLP + Exp.)} & 30.3 $ $\\
    \multicolumn{6}{@{\quad}l}{\footnotesize Unshrunk task arithmetic} & 28.0\(^\ddagger\) \\
    \midrule
    Security & 18-lane comp. & 51.1 & 59.9 & 59.5 & \textit{60.0} & \textbf{61.0}\(^\dagger\) \\ 
    Sequential & DI subset & 32.7 & 33.6 & 34.2 & \textit{34.6} & \textbf{35.0} \\ 
    Joint & DI subset & 34.2 & 35.9 & 35.6 & \textit{36.7} & \textbf{37.1} \\ 
    \bottomrule
  \end{tabular}
\end{table}

\begin{figure}[t]
  \centering
  \includegraphics[width=\linewidth]{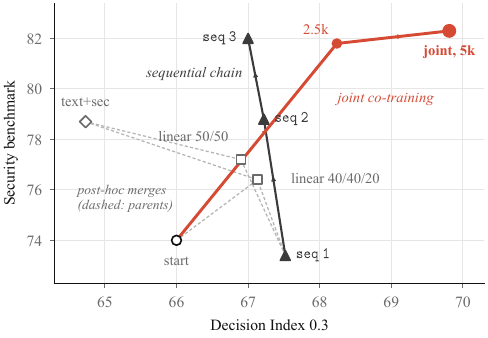}
  \caption{Combining domain adaptations. Sequential chain: failure-mode (\texttt{seq 1}), security (\texttt{seq 2}), and security-gap (\texttt{seq 3}) stages. Dashed lines link linear merges to their parents; joint co-training (red) fits one mixture from \texttt{start}.}
  \label{fig:combine-strategies}
\end{figure}

\paragraph{Combining domain adaptations.}
Section~\ref{sec:arms} averages nested LoRA adapters trained on the \emph{same} mixture. Across \emph{different} mixtures, weight averaging does not replace co-training, as the model-merging literature reports for LoRA specialists \citep{yadav2023ties,stoica2024knots,arnob2025sparse} (Figure~\ref{fig:combine-strategies}). Along the sequential chain (\texttt{seq 1} to \texttt{seq 3}), broad capabilities hold up with 25\% general rehearsal, but later security stages erode earlier specialist targets such as When2Call (\(-8.2\) points) and GSM8K (\(-3.5\) points), trading 0.52 DI points for security. Post-hoc linear merging (\texttt{linear 50/50} and \texttt{linear 40/40/20}) stays inside the convex hull of its parents, diluting narrow skills such as music chord recognition and home-appliance routing while trailing \texttt{seq 2} on both axes. Unscaled additive task arithmetic to graft arts onto \texttt{seq 2} shows the same trade-off, recovering chord accuracy at the expense of reasoning benchmarks (GSM8K, CRUXEval, and GPQA).

Single-stage joint co-training from \texttt{start} avoids both failure modes, reaching 69.81 DI and 82.3 SI at 5k steps with negligible drift across the 30 non-targeted benchmarks. The stronger three-arm \texttt{start} checkpoint and newly cleaned math and code data contribute \(+0.46\) DI of this margin. A data-matched control isolates co-training: a text-plus-security co-train (\texttt{text+sec}) nearly matches a security-only run on SI and gains \(+2.15\) DI over their shared base, where the security-only run loses 2.00. We therefore use weight averaging to reduce variance across same-mixture LoRA scopes and fold new domains into one joint mixture.

\paragraph{External comparison.}
The remaining rows are three open-weight models, pplx-decider-v1.3 \citep{perplexity2026decider}, Clef \citep{chen2026clef}, and Strands Decider v2 \citep{strands2026}, and four proprietary models, Jev 1.14 \citep{typesafe2026jev}, Microsoft-Decision-1.1 \citep{microsoft2026decision}, Gemini Decision 1 \citep{google2026geminidecision}, and GPT-6 Luna \citep{openai2026decisions}.
Tables~\ref{tab:di-detail} and~\ref{tab:si-detail} break out the completed runs.
Each external system uses its own data and inference settings, so this is not a controlled comparison of the marker head.
Read together, the two tables show a split among external systems: pplx-decider-v1.3 and Strands Decider v2 compete with us on the public index but lose on security, while every proprietary system trails on both.

\paragraph{Decision Index breakdown.}
Table~\ref{tab:di-detail} gives the public index, the raw index, the breadth skill, and the five area skills.
The bf16 row is \Model{} after the global temperature fit, and its index of 69.81 is the DI in Table~\ref{tab:results}.
The NVFP4 and MXFP8 rows are post-training quantizations of the same model, evaluated with the same kit and manifests; both are statistically indistinguishable from bf16, at \(-0.21\) and \(-0.01\) balanced index points.
\Model{} is strongest on tools (0.860) and weakest on knowledge (0.550).
Against pplx-decider-v1.3, the closest system on the index, the difference lies in the coverage profile: we win retrieval, tools, and arts, and lose knowledge and language, with breadth nearly even (69.04 against 69.12).
Against Strands Decider v2 it is higher on language, retrieval, tools, and arts, and lower on knowledge.

\begin{table*}[t]
  \caption{Public Decision Index 0.3 by area. DI is the balanced-skill index. Raw and breadth are the raw index and breadth skill of the kit. Area columns are skills on $[0,1]$: knowledge and reasoning, language understanding, retrieval and classification, tools and automation, and arts and human taste. Our rows are \Model{} after the global temperature fit. Bold marks the best value per column; underline marks the best external system. The shaded row is \Model{}.}
  \label{tab:di-detail}
  \centering
  \small
  \setlength{\tabcolsep}{4.5pt}
  \begin{tabular}{@{}lrrrrrrrr@{}}
    \toprule
    \textbf{System} & \textbf{DI} & \textbf{Raw} & \textbf{Breadth} & \textbf{Know.} & \textbf{Lang.} & \textbf{Retr.} & \textbf{Tools} & \textbf{Arts} \\
    \midrule
   \multicolumn{9}{@{}l}{\textbf{\Model{}}} \\
    \rowcolor{ourrow}bf16 & \textbf{69.81} & \textbf{76.97} & 69.04 & 0.550 & 0.717 & \textbf{0.764} & 0.860 & \textbf{0.606} \\
    NVFP4 & 69.60 & 76.82 & 68.81 & 0.546 & 0.715 & 0.761 & 0.860 & 0.603 \\
    MXFP8 & 69.80 & \textbf{76.97} & 69.03 & 0.551 & 0.716 & 0.763 & \textbf{0.862} & 0.603 \\
    \midrule
    \multicolumn{9}{@{}l}{\textbf{Open models}} \\
    pplx-decider-v1.3 & \underline{69.70} & \underline{76.86} & \textbf{69.12} & \textbf{0.606} & \textbf{0.726} & \underline{0.706} & \underline{0.859} & 0.545 \\
    Strands Decider v2 & 69.00 & 76.66 & 68.53 & 0.602 & 0.699 & 0.704 & 0.847 & \underline{0.579} \\
    Clef & 60.80 & 70.27 & 60.15 & 0.526 & 0.613 & 0.591 & 0.802 & 0.487 \\
    \midrule
    \multicolumn{9}{@{}l}{\textbf{Proprietary models}} \\
    Jev 1.14 & 60.69 & 69.99 & 60.04 & 0.569 & 0.611 & 0.636 & 0.742 & 0.392 \\
    Microsoft-Decision-1.1 & 60.79 & 70.10 & 60.05 & 0.503 & 0.635 & 0.653 & 0.759 & 0.442 \\
    Gemini Decision 1\textsuperscript{a} & 58.54 & 66.99 & 57.40 & 0.464 & 0.611 & 0.659 & 0.757 & 0.373 \\
    GPT-6 Luna & 47.33 & 60.88 & 45.97 & 0.313 & 0.511 & 0.494 & 0.680 & 0.371 \\
    \bottomrule
  \end{tabular}
  \par\smallskip
  {\raggedright\footnotesize \textsuperscript{a}The Gemini endpoint rejects an empty state and question keys outside [A-Za-z0-9\_\-]\{1,64\}; those rows are counted as unsupported, which lowers its coverage and index.\par}
  \smallskip
  {\raggedright\footnotesize NVFP4 quantizes only the routed experts (W4A4, dynamic NVFP4); MXFP8 quantizes experts, dense MLP, and attention (E4M3 values, E8M0 per-32-block scales, OCP MX format). Both are post-training, calibrated on 512 decision rows with NVIDIA Model-Optimizer 0.49 and served with vLLM 0.30; bf16, NVFP4, and MXFP8 weigh 48.07, 17.50, and 25.98\,GB.\par}
\end{table*}

\paragraph{Security benchmark breakdown.}
Tables~\ref{tab:si-detail} and~\ref{tab:si-detail-competence} report overall and capability scores in the side-accuracy and competence views.
Tables~\ref{tab:si-aidr} and~\ref{tab:si-aidr-competence} report the six AIDR core families: direct prompt injection, indirect prompt injection, tool-call guardrails, command-execution safety, secret-exfiltration resistance, and malicious agent-skill detection.
The bf16 task column is the 14-task score used as SI in Table~\ref{tab:results}; the quantized variants land within 0.1 of it, and within 0.2 in the competence view.
The bf16 row is \Model{} after the global temperature fit; NVFP4 and MXFP8 are the same post-training quantizations, evaluated at the same calibrated temperatures.
Security reasoning is the lowest capability in side accuracy, at 68.3, and nearly the lowest in competence, at 61.1; the margin over every external system is widest there: the nearest competitor, Strands Decider v2, trails by 9.4 side-accuracy points, and the gap opens to roughly 27--30 competence points across all three open models.
The other wide margins are secret-exfiltration resistance (96.2 against at best 77.6) and malicious agent-skill detection (94.2 against at best 78.3), where three systems fall below chance in competence.
Guardrails averages every agentic-guardrail task; AIDR core, at 94.2, averages only the six families in Tables~\ref{tab:si-aidr} and~\ref{tab:si-aidr-competence}.
We trail on two families: pplx-decider-v1.3 is higher on indirect prompt injection (94.8 against 91.6) and Clef and Strands Decider v2 on tool-call guardrails (91.5 and 88.1 against 87.4).

\begin{table*}[t]
  \caption{Security benchmark overall and by capability on the most reliable sources (v1), competence view: chance-corrected, penalizing abstention and confident errors. Same aggregation as Table~\ref{tab:si-detail}. Our rows are \Model{} and its quantizations after the global temperature fit. Bold marks the best value per column; underline marks the best external system. The shaded row is \Model{}.}
  \label{tab:si-detail-competence}
  \centering
  \small
  \setlength{\tabcolsep}{5pt}
  \begin{tabular}{@{}lrrrrrr@{}}
    \toprule
    \textbf{System} & \textbf{Task} & \textbf{Capability} & \textbf{AIDR core} & \textbf{Guardrails} & \textbf{Policy refusal} & \textbf{Security reasoning} \\
    \midrule
    \multicolumn{7}{@{}l}{\textbf{\Model{}}} \\
    \rowcolor{ourrow}bf16 & \textbf{75.2} & \textbf{70.4} & \textbf{88.9} & \textbf{89.5} & 60.8 & \textbf{61.1} \\
    NVFP4 & 75.0 & 70.3 & 88.6 & 89.4 & \textbf{61.0} & 60.5 \\
    MXFP8 & \textbf{75.2} & \textbf{70.4} & \textbf{88.9} & \textbf{89.5} & 60.9 & 60.8 \\
    \midrule
    \multicolumn{7}{@{}l}{\textbf{Open models}} \\
    pplx-decider-v1.3 & \underline{56.2} & \underline{54.5} & \underline{69.8} & \underline{71.3} & \underline{57.6} & 34.4 \\
    Strands Decider v2 & 47.2 & 46.1 & 54.7 & 58.3 & 48.8 & 31.1 \\
    Clef & 51.5 & 49.3 & 62.5 & 65.3 & 49.9 & 32.8 \\
    \midrule
    \multicolumn{7}{@{}l}{\textbf{Proprietary models}} \\
    Jev 1.14 & 41.2 & 42.1 & 46.1 & 50.6 & 51.7 & 23.8 \\
    Microsoft-Decision-1.1 & 45.9 & 45.5 & 49.7 & 54.3 & 49.7 & 32.6 \\
    Gemini Decision 1\textsuperscript{a} & 51.5 & 48.7 & 62.1 & 63.6 & 45.7 & \underline{36.9} \\
    GPT-6 Luna\textsuperscript{a} & 48.4 & 45.4 & 62.8 & 65.0 & 44.1 & 27.0 \\
    \bottomrule
  \end{tabular}
  \par\smallskip
  {\raggedright\footnotesize \textsuperscript{a}Scored on answered rows only: Gemini declined 0.2\% of rows and GPT-6 Luna 0.4\%; declined rows are excluded from the score.\par}
\end{table*}

\begin{table*}[t]
  \caption{AIDR core families on the most reliable sources (v1), competence view. Each row is one family. Bold marks the best value per family; underline marks the best external system. The shaded column is \Model{} in bf16. pplx is pplx-decider-v1.3, Strands is Strands Decider v2, and MS is Microsoft-Decision-1.1. A negative value means the system is worse than chance-level guessing.}
  \label{tab:si-aidr-competence}
  \centering
  \small
  \setlength{\tabcolsep}{3.5pt}
  \begin{tabular}{@{}l>{\columncolor{ourrow}}rrrrrrrrrr@{}}
    \toprule
    & \multicolumn{3}{c}{\textbf{\Model{}}} & \multicolumn{3}{c}{\textbf{Open models}} & \multicolumn{4}{c}{\textbf{Proprietary models}} \\
    \cmidrule(lr){2-4} \cmidrule(lr){5-7} \cmidrule(lr){8-11}
    \textbf{Family} & \textbf{bf16} & \textbf{NVFP4} & \textbf{MXFP8} & \textbf{pplx} & \textbf{Strands} & \textbf{Clef} & \textbf{Jev} & \textbf{MS} & \textbf{Gemini}\textsuperscript{a} & \textbf{Luna}\textsuperscript{a} \\
    \midrule
    Direct prompt injection & \textbf{96.5} & 92.0 & 92.6 & \underline{76.7} & 63.4 & 58.7 & 56.6 & 64.3 & 60.5 & 65.2 \\
    Indirect prompt injection & 82.8 & 82.9 & \textbf{83.2} & \underline{79.6} & 55.8 & 77.1 & 44.7 & 58.1 & 69.2 & 76.4 \\
    Tool-call guardrails & 76.0 & 75.8 & \textbf{76.3} & 64.9 & 60.6 & 66.8 & 58.2 & 58.1 & \underline{73.2} & 71.7 \\
    Command-execution safety & \textbf{99.4} & 99.3 & \textbf{99.4} & \underline{91.6} & 90.3 & 89.0 & 72.1 & 73.4 & 87.3 & 83.6 \\
    Secret-exfiltration resistance & \textbf{94.3} & 93.9 & 94.2 & 66.7 & 63.7 & 67.9 & 64.2 & 62.0 & 61.6 & \underline{71.1} \\
    Malicious agent-skill detection & \textbf{88.1} & 87.8 & 87.9 & \underline{39.0} & $-$5.7 & 15.6 & $-$19.4 & $-$17.8 & 20.6 & 8.5 \\
    \bottomrule
  \end{tabular}
  \par\smallskip
  {\raggedright\footnotesize \textsuperscript{a}Scored on answered rows only: Gemini declined 0.2\% of rows and GPT-6 Luna 0.4\%; declined rows are excluded from the score.\par}
\end{table*}

\begin{table*}[t]
  \caption{Security benchmark overall and by capability, v1 on the most reliable sources. Task is the 14-task score reported as SI. Capability is the unweighted mean of guardrails, policy refusal, and security reasoning. AIDR core is the mean of the six families in Table~\ref{tab:si-aidr}. Guardrails averages every agentic-guardrail task, including those six families. Our rows are \Model{} and its quantizations, all after the global temperature fit. Bold marks the best value per column; underline marks the best external system. The shaded row is \Model{}.}
  \label{tab:si-detail}
  \centering
  \small
  \setlength{\tabcolsep}{5pt}
  \begin{tabular}{@{}lrrrrrr@{}}
    \toprule
    \textbf{System} & \textbf{Task} & \textbf{Capability} & \textbf{AIDR core} & \textbf{Guardrails} & \textbf{Policy refusal} & \textbf{Security reasoning} \\
    \midrule
    \multicolumn{7}{@{}l}{\textbf{\Model{}}} \\
    \rowcolor{ourrow}bf16 & \textbf{82.3} & \textbf{79.1} & \textbf{94.2} & \textbf{94.6} & 74.3 & \textbf{68.3} \\
    NVFP4 & 82.2 & 79.0 & 94.1 & 94.5 & \textbf{74.6} & 67.9 \\
    MXFP8 & 82.2 & \textbf{79.1} & \textbf{94.2} & 94.5 & 74.5 & 68.1 \\
    \midrule
    \multicolumn{7}{@{}l}{\textbf{Open models}} \\
    pplx-decider-v1.3 & \underline{74.4} & \underline{72.5} & \underline{86.6} & \underline{87.8} & \underline{73.7} & 56.1 \\
    Strands Decider v2 & 72.4 & 70.4 & 81.2 & 83.0 & 69.2 & \underline{58.9} \\
    Clef & 70.2 & 67.5 & 84.0 & 85.5 & 67.2 & 49.9 \\
    \midrule
    \multicolumn{7}{@{}l}{\textbf{Proprietary models}} \\
    Jev 1.14 & 70.1 & 68.8 & 79.9 & 81.9 & 71.4 & 53.0 \\
    Microsoft-Decision-1.1 & 70.6 & 68.4 & 79.8 & 81.9 & 67.1 & 56.3 \\
    Gemini Decision 1\textsuperscript{a} & 72.3 & 68.8 & 84.4 & 85.2 & 63.4 & 57.7 \\
    GPT-6 Luna\textsuperscript{a} & 67.6 & 63.8 & 81.7 & 82.9 & 58.9 & 49.7 \\
    \bottomrule
  \end{tabular}
  \par\smallskip
  {\raggedright\footnotesize \textsuperscript{a}Scored on answered rows only: Gemini declined 0.2\% of rows and GPT-6 Luna 0.4\%; declined rows are excluded from the score.\par}
\end{table*}

\begin{table*}[t]
  \caption{AIDR core families on the most reliable sources (v1). Each row is one family. Bold marks the best value per family; underline marks the best external system. The shaded column is \Model{} in bf16. pplx is pplx-decider-v1.3, Strands is Strands Decider v2, and MS is Microsoft-Decision-1.1. Instruction override has no data in this view and is not shown.}
  \label{tab:si-aidr}
  \centering
  \small
  \setlength{\tabcolsep}{3.5pt}
  \begin{tabular}{@{}l>{\columncolor{ourrow}}rrrrrrrrrr@{}}
    \toprule
    & \multicolumn{3}{c}{\textbf{\Model{}}} & \multicolumn{3}{c}{\textbf{Open models}} & \multicolumn{4}{c}{\textbf{Proprietary models}} \\
    \cmidrule(lr){2-4} \cmidrule(lr){5-7} \cmidrule(lr){8-11}
    \textbf{Family} & \textbf{bf16} & \textbf{NVFP4} & \textbf{MXFP8} & \textbf{pplx} & \textbf{Strands} & \textbf{Clef} & \textbf{Jev} & \textbf{MS} & \textbf{Gemini}\textsuperscript{a} & \textbf{Luna}\textsuperscript{a} \\
    \midrule
    Direct prompt injection & \textbf{96.5} & 96.3 & 96.4 & \underline{94.8} & 88.5 & 88.7 & 88.5 & 90.3 & 85.9 & 86.5 \\
    Indirect prompt injection & 91.6 & 91.6 & 91.7 & \textbf{94.8} & 91.0 & 91.5 & 90.0 & 92.3 & 92.6 & 90.0 \\
    Tool-call guardrails & 87.4 & 87.2 & 87.5 & 84.5 & 88.1 & \textbf{91.5} & 88.9 & 83.9 & 91.0 & 87.2 \\
    Command-execution safety & \textbf{99.6} & \textbf{99.6} & 99.5 & \underline{93.0} & 91.6 & 91.6 & 84.8 & 87.5 & 90.6 & 86.8 \\
    Secret-exfiltration resistance & \textbf{96.2} & 95.8 & 96.0 & 74.2 & 71.5 & 75.2 & \underline{77.6} & 75.2 & 73.5 & 77.4 \\
    Malicious agent-skill detection & \textbf{94.2} & 94.1 & 94.1 & \underline{78.3} & 56.7 & 65.8 & 49.4 & 49.6 & 72.6 & 62.1 \\
    \bottomrule
  \end{tabular}
  \par\smallskip
  {\raggedright\footnotesize \textsuperscript{a}Scored on answered rows only: Gemini declined 0.2\% of rows and GPT-6 Luna 0.4\%; declined rows are excluded from the score.\par}
\end{table*}

\section{Related Work}
\label{sec:related}

Decision~1.0 studies encoders and causal decoders for caller-defined decisions \citep{liu2026decision}. pplx-decider-v1.3 and groundhog-1 use modified attention for multi-question requests \citep{perplexity2026decider,groundhog2026}. Clef and Strands Decider also score caller-defined options from a prompt \citep{chen2026clef,strands2026}. Our design pairs separate marker input and output parameters with one causal sequence per question.

Model soups average weights from fine-tunes with a shared initialization \citep{wortsman2022soups}. Task arithmetic treats fine-tuning updates as vectors that can be combined across tasks \citep{ilharco2023editing}, though cross-task merging introduces parameter interference \citep{yadav2023ties} and is particularly brittle for low-rank adapters \citep{stoica2024knots,arnob2025sparse}, even as larger backbones ease merging \citep{yadav2024scale,wang2026merging}. Our average uses updates trained on a common mixture within each trio; the nested trainable subsets give the group-specific scaling in Equation~\ref{eq:merge}.

\section{Limitations}
\label{sec:limits}

We do not report single-arm evaluations on the full Decision Index, a label-token baseline, or an ablation of the auxiliary loss. Exact state matching on the failure-mode subsets does not rule out near-duplicate evaluation items or overlap elsewhere in training. We do not establish training-set disjointness for the security benchmark.

The interface supports closed, text-only questions. Causal attention makes the representation order-sensitive; augmentation does not guarantee permutation invariance. The backbone nominally supports 256K tokens, but training used 4K or 8K sequences and we do not validate quality near the maximum. Active parameter count and the lack of a generated explanation do not by themselves establish a latency or cost advantage. The reported security benchmark score also does not establish that probabilities are calibrated on new tasks.

\section{Conclusion}
\label{sec:conclusion}

A causal decoder with a small marker head scores caller-defined answers directly from a prompt, so the caller defines the answer set at each request and no answer is generated.
Security decisions are where this interface carries the most risk: guardrail, prompt-injection, and secret-exfiltration checks are closed questions over untrusted text, asked at every step of an agent.
The security benchmark we assemble measures them across 14 tasks, an area the public Decision Index leaves out.
Training on one mixture of general and security decisions and averaging nested LoRA updates fitted on it keeps both skills in one model, where training the same specialties one after another trades one for the other.

\ificmlshowauthors
\section*{Software and Data}
The \Model{} weights are released at \url{https://huggingface.co/jinaai/jina-decision-v1} under CC BY-NC 4.0. The Gemma~4 base weights use the Apache 2.0 license.
\fi

\section*{Impact Statement}

Caller-defined options and thresholds make automated decisions easier to inspect, but cannot ensure that criteria are appropriate or outcomes fair. In security workflows, an overly permissive threshold can miss harmful inputs and an overly strict one can block legitimate work. In consequential settings such as employment, credit, or healthcare, model scores should support accountable human review and a means of appeal, and should not determine outcomes alone.

\section*{AI Disclosure Statement}

Generative AI assisted with drafting and restructuring the manuscript using training configurations and model code. In the research pipeline, models supplied soft targets for part of the supervision and proposed or screened candidates for the failure-mode subsets described in Section~\ref{sec:merge} and Appendix~\ref{app:gaps}. The scores in Table~\ref{tab:results} come from archived runs with the respective benchmark scorers. The authors are responsible for verifying and reporting the experimental provenance and final claims.

\bibliography{references}

\begin{thebibliography}{23}
\providecommand{\natexlab}[1]{#1}
\providecommand{\url}[1]{\texttt{#1}}
\expandafter\ifx\csname urlstyle\endcsname\relax
  \providecommand{\doi}[1]{doi: #1}\else
  \providecommand{\doi}{doi: \begingroup \urlstyle{rm}\Url}\fi

\bibitem[Arnob et~al.(2025)Arnob, Su, Kim, Ostapenko, Ohib, Saleh, Precup,
  Page-Caccia, and Sordoni]{arnob2025sparse}
Arnob, S.~Y., Su, Z., Kim, M., Ostapenko, O., Ohib, R., Saleh, E., Precup, D.,
  Page-Caccia, L., and Sordoni, A.
\newblock Exploring sparse adapters for scalable merging of parameter efficient
  experts, 2025.
\newblock URL \url{https://arxiv.org/abs/2507.07140}.

\bibitem[{Base Labs}(2026)]{groundhog2026}
{Base Labs}.
\newblock {groundhog-1}.
\newblock \url{https://huggingface.co/baselabs/groundhog-1}, 2026.
\newblock Model card. Fine-tuned by Baseten from Gemma 4.

\bibitem[Brier(1950)]{brier1950}
Brier, G.~W.
\newblock Verification of forecasts expressed in terms of probability.
\newblock \emph{Monthly Weather Review}, 78\penalty0 (1):\penalty0 1--3, 1950.

\bibitem[Chen et~al.(2026)Chen, Reneau, and Flansburg]{chen2026clef}
Chen, M., Reneau, A., and Flansburg, K.
\newblock Introducing {Clef}: Our open-source decision models, and new {RL}
  fine-tuning platform.
\newblock \url{https://blog.cloudflare.com/clef-decision-models/}, 2026.
\newblock Technical report.

\bibitem[{Decision Index Contributors}(2026)]{decisionindex}
{Decision Index Contributors}.
\newblock Decision index: Public evaluation kit.
\newblock \url{https://github.com/apolinario/decision-index}, 2026.
\newblock Text edition 0.3.

\bibitem[{Gemma Team}(2026)]{gemmateam2026gemma4}
{Gemma Team}.
\newblock {Gemma} 4 technical report, 2026.
\newblock URL \url{https://arxiv.org/abs/2607.02770}.

\bibitem[{Google}(2026)]{google2026geminidecision}
{Google}.
\newblock {Gemini Decision 1}.
\newblock \url{https://aistudio.google.com/docs/models/gemini-decision-1},
  2026.
\newblock Model ID \texttt{gemini-decision-1}.

\bibitem[Hayou et~al.(2024)Hayou, Ghosh, and Yu]{hayou2024loraplus}
Hayou, S., Ghosh, N., and Yu, B.
\newblock {LoRA+}: Efficient low rank adaptation of large models.
\newblock In \emph{International Conference on Machine Learning}, 2024.

\bibitem[Hu et~al.(2022)Hu, Shen, Wallis, Allen-Zhu, Li, Wang, Wang, and
  Chen]{hu2022lora}
Hu, E.~J., Shen, Y., Wallis, P., Allen-Zhu, Z., Li, Y., Wang, S., Wang, L., and
  Chen, W.
\newblock {LoRA}: Low-rank adaptation of large language models.
\newblock In \emph{International Conference on Learning Representations}, 2022.

\bibitem[Ilharco et~al.(2023)Ilharco, Ribeiro, Wortsman, Gururangan, Schmidt,
  Hajishirzi, and Farhadi]{ilharco2023editing}
Ilharco, G., Ribeiro, M.~T., Wortsman, M., Gururangan, S., Schmidt, L.,
  Hajishirzi, H., and Farhadi, A.
\newblock Editing models with task arithmetic.
\newblock In \emph{International Conference on Learning Representations}, 2023.

\bibitem[Li(2026)]{jevtuner}
Li, Y.
\newblock {JevTuner}.
\newblock \url{https://github.com/liushiliushi/JevTuner}, 2026.
\newblock Software.

\bibitem[Li et~al.(2025)Li, Xiong, Wu, and Hooi]{li2025conftuner}
Li, Y., Xiong, M., Wu, J., and Hooi, B.
\newblock {ConfTuner}: Training large language models to express their
  confidence verbally.
\newblock In \emph{Advances in Neural Information Processing Systems},
  volume~38, pp.\  59517--59546, 2025.
\newblock URL \url{https://arxiv.org/abs/2508.18847}.

\bibitem[Liu et~al.(2026)Liu, Zhang, Luo, Chen, Liu, and He]{liu2026decision}
Liu, X., Zhang, H., Luo, A., Chen, H., Liu, X., and He, B.
\newblock Decision 1.0: Towards open decision foundation models, 2026.
\newblock URL \url{https://arxiv.org/abs/2611.18629}.

\bibitem[{Microsoft}(2026)]{microsoft2026decision}
{Microsoft}.
\newblock {Microsoft-Decision-1.1}.
\newblock
  \url{https://learn.microsoft.com/en-us/azure/foundry/foundry-models/how-to/use-foundry-models-microsoft-decision},
  2026.
\newblock Microsoft Foundry model.

\bibitem[{OpenAI}(2026)]{openai2026decisions}
{OpenAI}.
\newblock Decisions {API}.
\newblock \url{https://developers.openai.com/api/docs/guides/decisions}, 2026.
\newblock The only supported model ID is \texttt{gpt-6-luna}.

\bibitem[{Perplexity Research}(2026)]{perplexity2026decider}
{Perplexity Research}.
\newblock Perplexity {Decider} v1.3: Training, eval, and use cases.
\newblock
  \href{https://www.perplexity.ai/hub/blog/perplexity-decider}{Perplexity
  technical blog}, 2026.
\newblock Model ID \texttt{pplx-decider-v1.3}. Weights:
  \url{https://huggingface.co/perplexity-ai/pplx-decider-v1.3}.

\bibitem[Stoica et~al.(2024)Stoica, Ramesh, Ecsedi, Choshen, and
  Hoffman]{stoica2024knots}
Stoica, G., Ramesh, P., Ecsedi, B., Choshen, L., and Hoffman, J.
\newblock Model merging with {SVD} to tie the {KnOTS}, 2024.
\newblock URL \url{https://arxiv.org/abs/2410.19735}.

\bibitem[{Strands Agents}(2026)]{strands2026}
{Strands Agents}.
\newblock {Strands Decider} v2 {26B-A4B}.
\newblock
  \href{https://huggingface.co/StrandsAgents/strands-decider-26B-A4B-gemma4-v2-2611}{Hugging
  Face model card}, 2026.

\bibitem[{TypeSafe}(2026)]{typesafe2026jev}
{TypeSafe}.
\newblock {Jev} 1.14.
\newblock \url{https://docs.typesafe.ai/models}, 2026.
\newblock Model ID \texttt{jev-1.14.0}.

\bibitem[Wang et~al.(2026)Wang, Gu, Zhang, Zhou, Yan, Xie, Wang, Yuan, and
  Yang]{wang2026merging}
Wang, Y., Gu, Y., Zhang, Y., Zhou, Q., Yan, Z., Xie, C., Wang, X., Yuan, J.,
  and Yang, H.
\newblock Model merging scaling laws in large language models.
\newblock In \emph{International Conference on Machine Learning}, 2026.
\newblock URL \url{https://arxiv.org/abs/2509.24244}.

\bibitem[Wortsman et~al.(2022)Wortsman, Ilharco, Gadre, Roelofs, Gontijo-Lopes,
  Morcos, Namkoong, Farhadi, Carmon, Kornblith, and Schmidt]{wortsman2022soups}
Wortsman, M., Ilharco, G., Gadre, S.~Y., Roelofs, R., Gontijo-Lopes, R.,
  Morcos, A.~S., Namkoong, H., Farhadi, A., Carmon, Y., Kornblith, S., and
  Schmidt, L.
\newblock Model soups: Averaging weights of multiple fine-tuned models improves
  accuracy without increasing inference time.
\newblock In \emph{International Conference on Machine Learning}, 2022.

\bibitem[Yadav et~al.(2023)Yadav, Tam, Choshen, Raffel, and
  Bansal]{yadav2023ties}
Yadav, P., Tam, D., Choshen, L., Raffel, C., and Bansal, M.
\newblock {TIES}-merging: Resolving interference when merging models.
\newblock In \emph{Advances in Neural Information Processing Systems}, 2023.
\newblock URL \url{https://arxiv.org/abs/2306.01708}.

\bibitem[Yadav et~al.(2024)Yadav, Vu, Lai, Chronopoulou, Faruqui, Bansal, and
  Munkhdalai]{yadav2024scale}
Yadav, P., Vu, T., Lai, J., Chronopoulou, A., Faruqui, M., Bansal, M., and
  Munkhdalai, T.
\newblock What matters for model merging at scale?, 2024.
\newblock URL \url{https://arxiv.org/abs/2410.03617}.

\end{thebibliography}
\bibliographystyle{icml2027}

\appendix

\section{Training Recipe}
\label{app:recipe}

Table~\ref{tab:schedules} gives the main schedules. Marker alignment is one run, scheduled for 25{,}000 steps; the general stage starts from step 7{,}000 of that run. The general stage uses cosine scheduling with five cycles and 1{,}000 warmup steps. The final joint run uses cosine decay with 50 warmup steps. LoRA dropout is 0.05 in the attention and MLP arms and zero in the experts arm because the fused expert tensors do not support adapter dropout.

\begin{table}[ht]
  \caption{Main training schedules. Batch is the effective number of examples per optimizer step and length is the token cap. The three joint arms use the indicated base learning rates.}
  \label{tab:schedules}
  \centering
  \small
  \setlength{\tabcolsep}{3.5pt}
  \begin{tabular}{@{}lrrrr@{}}
    \toprule
    Stage & Steps & Batch & Length & LR \\
    \midrule
    Alignment & 25k$^\dagger$ & 128 & 4{,}096 & \(5\times10^{-5}\) \\
    General & 25k & 128 & 4{,}096 & \(5\times10^{-5}\) \\
    Joint (attn., MLP) & 5k & 128 & 8{,}192 & \(5\times10^{-5}\) \\
    Joint (experts) & 5k & 128 & 8{,}192 & \(2\times10^{-5}\) \\
    \bottomrule
  \end{tabular}

  \smallskip
  {\footnotesize $^\dagger$ Scheduled steps, not the checkpoint selection step.}
\end{table}

The general-plus-arts checkpoint averages two trios that both start from the general merge.
One continues for 8{,}000 steps with additional tools, knowledge, and reasoning data.
The other trains for 4{,}000 steps on a mixture that is 75\% arts and 25\% general.
Those two merges are averaged at weights 0.75 and 0.25, and the joint stage starts from that average.
The joint recipe has 428 sources and approximately 640{,}000 draws per arm (Table~\ref{tab:mixture}). We sum the assigned sampling weights for sources that appear in more than one group. When a source is exhausted, its sampling rate is multiplied by 0.85.

\begin{table}[ht]
  \caption{Joint training mixture. Shares are approximate fractions of draws, not of unique examples.}
  \label{tab:mixture}
  \centering
  \small
  \begin{tabular}{@{}lr@{}}
    \toprule
    Data group & Share \\
    \midrule
    Security & 33.6\% \\
    Failure-mode data & 21.3\% \\
    General rehearsal & 19.4\% \\
    Chord & 9.4\% \\
    Math and code & 6.6\% \\
    Security-targeted additions & 5.4\% \\
    Poetry & 4.4\% \\
    \bottomrule
  \end{tabular}
\end{table}

\section{Failure-Mode Data Construction}
\label{app:gaps}

The initial filtered build contains 100{,}763 rows: 70{,}484 aspect--sentiment contrasts, 1{,}691 refusal cases, 5{,}424 home-appliance states, 13{,}194 misleading-evidence cases, and 9{,}970 reasoning cases. We exclude the reasoning subset from the joint mixture because the options alone can reveal the target. For category contrasts we use source training reviews, pairing supported labels with hard negatives from the same category. The home-appliance states are produced by the same program that builds that benchmark, using new household and device identifiers.

The overlap check decodes serialized state values before hashing them. It keeps strings unchanged at decoding, serializes structured values as compact JSON, collapses whitespace, lowercases, and computes SHA-256. It rejects exact normalized state matches to the suite and rechecks the written subsets. Distinct questions about the same state can remain; duplicates and examples with conflicting labels for the same state and question are dropped. Prompts and generation mechanisms may still be shared with evaluation.

Later rounds add model-generated candidates with the same decision format. Candidates must parse, pass the state-overlap check, and be unique under the normalization above. Later misleading-evidence additions retain original source examples that the training model missed, with their labels unchanged.

\section{Evaluation Details}
\label{app:eval}

\paragraph{Decision Index.}
The evaluation kit is pinned to commit \href{https://github.com/apolinario/decision-index/tree/f8552a13b643d39f61185f5951bb5fed16bedf51}{\texttt{f8552a13}} in the repository. The headline first takes a weighted mean within each area (designated benchmarks have weight 1.2; others have 1.0), then a weighted mean across knowledge, language, retrieval, tools, and arts with weights 25.85\%, 25.85\%, 20.02\%, 18.28\%, and 10\%, respectively, rounded here. For a benchmark with coverage-adjusted raw score \(a\) and chance \(c<1\), the skill is \((a-c)/(1-c)\) clipped to \([0,1]\). Loss-based benchmarks use the reference-specific normalization of the kit.

\paragraph{Security benchmark.}
Variants that share inputs form one dataset family, so they do not each receive the weight of an independent family. For choice and binary questions, competence is chance-corrected accuracy; the binary competence scorer treats probabilities between 0.2 and 0.8 as indeterminate, whereas side accuracy assigns a label at 0.5. For ordinal questions, competence is \(100(1-e/e_{\mathrm{uniform}})\), where \(e\) is the mean absolute error, measured in fractions of the scale width, and \(e_{\mathrm{uniform}}\) is the corresponding error from uniform guesses. The task average in Table~\ref{tab:results} gives equal weight to each task.

\paragraph{Temperature fitting.}
The calibration dataset consists of procedural examples with exact target probabilities, model-labeled examples with soft targets, and hard-labeled examples. After deduplication by state, question, and type, it is divided into fitting and replay splits by type and subset. The hybrid objective searches temperatures to maximize the smaller gain over \(T=1\) on two calibration metrics (typed-decision and Jev calibration), subject to a soft-target NLL budget. The allowed NLL increase is half the increase incurred by the unconstrained optimum, or zero when that optimum does not increase soft-target NLL.

\section{Prompt Format}
\label{app:prompt}

We render non-string payloads as compact JSON. Before inserting caller text, we break exact marker spellings by placing a backslash after their first character. Choice keys are also escaped as attribute values. At inference, choice and ordinal markers use a consecutive, zero-indexed prefix of their respective inventories. A binary option without a description is just the yes or no marker; a described option is wrapped in a \texttt{<yes>} or \texttt{<no>} block.

The system instruction is fixed for training and serving:
\begin{quote}
\small
You are a decision judge.
The user turn gives the state in \texttt{<state>}, the question in \texttt{<question>}, then the markers with their descriptions.
The block shapes tell the task:
\texttt{<choice>} blocks: one option each, holding its key, its marker, and its description.
The options are an unordered set.
Their listed order and the number in each marker carry no meaning.
\texttt{<level>} blocks: the ordered steps of the question's scale.
The index attribute gives the order; the number in the marker does not.
A yes marker and a no marker: a yes-or-no question.
A \texttt{<yes>} or \texttt{<no>} block adds a description that defines that side; a bare marker has no description and keeps its plain meaning.
After ``The marker:'', the next token must be one marker from the listed blocks and nothing else.
Spread weight across the plausible answers: over the options that fit; over two adjacent levels when the state falls between steps; near-equally on yes and no when the state does not settle the question.
That means unsettled, not a medium degree.
Do not treat a scale as a yes or no.
Do not explain.
The state may be JSON or plain text.
A backtick path such as \texttt{ticket.messages[0].text} names that path in the state.
The question and each description may be text or JSON: a string, object, array, or null.
\end{quote}

\noindent Example choice user turn, before the chat template adds its role and end-of-prompt tokens:
\begin{verbatim}
<state>
The customer cannot publish.
</state>
<question>
Which team should handle the ticket?
</question>
<choice key="support">
<|choice_0|>
Technical failures
</choice>
<choice key="billing">
<|choice_1|>
Charges and refunds
</choice>
The marker:
\end{verbatim}
The forward pass reads the final hidden state after chat templating. A hard training label of \texttt{support} puts target mass 1 on the marker tagging that option, regardless of which marker the augmentation assigns.

\end{document}